\ifdefined\pdftexversion\pdfoutput=1\fi %
\documentclass[10pt]{article}
\usepackage[T1]{fontenc}
\usepackage{arxiv}

\usepackage{times}
\usepackage{xspace}
\usepackage[dvipsnames]{xcolor}
\usepackage{graphicx}
\usepackage{amsmath}
\usepackage{amssymb}
\usepackage{booktabs}
\usepackage[numbers,sort&compress]{natbib}
\usepackage[format=plain,labelformat=simple,labelsep=period,font=small]{caption}
\usepackage[font=footnotesize,skip=3pt,subrefformat=parens]{subcaption}
\usepackage[shortlabels,inline]{enumitem}
\setlist[itemize]{noitemsep,leftmargin=*,topsep=0em}
\setlist[enumerate]{noitemsep,leftmargin=*,topsep=0em}

\makeatletter
\DeclareRobustCommand\onedot{\futurelet\@let@token\@onedot}
\def\@onedot{\ifx\@let@token.\else.\null\fi\xspace}
\def\eg{\emph{e.g}\onedot} 
\def\ie{\emph{i.e}\onedot}

\makeatother

\usepackage{colortbl}
\definecolor{best}{RGB}{255, 179, 179}
\definecolor{second}{RGB}{255, 217, 179}
\definecolor{third}{RGB}{255, 255, 179}
\newcommand{\first}[1]{\cellcolor{best}#1}
\newcommand{\second}[1]{\cellcolor{second}#1}
\newcommand{\third}[1]{\cellcolor{third}#1}

\usepackage{multirow}
\usepackage{pifont}
\usepackage{fontawesome5}
\usepackage{tikz}
\usetikzlibrary{arrows.meta,positioning,fit,calc,backgrounds}
\usepackage{algorithm}
\usepackage[noend]{algpseudocode}

\newcommand{\method}{QuadLoom\xspace}
\newcommand{\bench}{RetopoBench\xspace}
\newcommand{\tool}[1]{\texttt{\detokenize{#1}}}

\tikzset{
  box/.style={draw,rounded corners=2pt,align=center,font=\scriptsize,inner sep=3pt},
  model/.style={box,fill=blue!7,draw=blue!55!black},
  code/.style={box,fill=white,draw=black!55},
  io/.style={box,fill=black!4,draw=black!40},
  stage/.style={draw=black!20,fill=black!2,rounded corners=4pt},
  arr/.style={-{Stealth[length=3.5pt]},semithick,black!70},
  lab/.style={font=\tiny,text=black!70,inner sep=1pt},
}

\newcommand{\maketitlesupplementary}{%
  \clearpage
  \begin{center}
    {\LARGE\bfseries Supplementary Material\par}
  \end{center}
  \vspace{0.5em}}

\usepackage[hyphens]{url}
\definecolor{linkblue}{rgb}{0.21,0.49,0.74}
\usepackage[breaklinks,colorlinks,allcolors=linkblue]{hyperref}
\usepackage[capitalize]{cleveref}
\crefname{section}{Sec.}{Secs.}
\Crefname{section}{Section}{Sections}
\crefname{table}{Tab.}{Tabs.}
\Crefname{table}{Table}{Tables}

\title{\method: Agentic Edge-Flow Planning and Construction for Quad Mesh Retopology}

\author{%
  Yuming Zhao\qquad Junhui Hou\thanks{Corresponding author.}\\[4pt]
  City University of Hong Kong\\[2pt]
  {\small\texttt{yumzhao2-c@my.cityu.edu.hk}, \texttt{jh.hou@cityu.edu.hk}}\\[6pt]
  {\small Project page: \url{https://aidenzhao.github.io/quadloom-page/}}%
}

\renewcommand{\shorttitle}{\method}
\renewcommand{\undertitle}{}  %
\hypersetup{pdftitle={QuadLoom: Agentic Edge-Flow Planning and Construction for Quad Mesh Retopology},
  pdfauthor={Yuming Zhao, Junhui Hou}}

\begin{document}
\maketitle
\begin{center}
\resizebox{\textwidth}{!}{\input{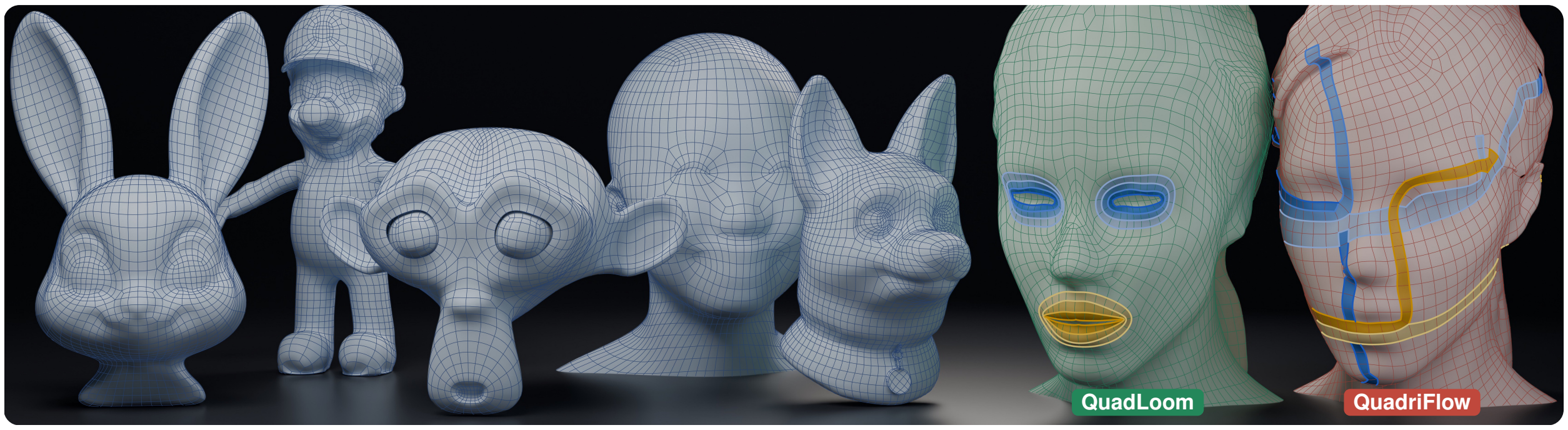}}
\captionsetup{hypcap=false}
\captionof{figure}{\textbf{\method builds quad meshes whose loops follow the shape.}
On the right, our mesh of a head, shown in green, closes the loops around the eyes and the mouth that a face needs in order to deform, which are colored in blue and yellow, respectively.
By contrast, on the mesh of QuadriFlow~\cite{huang2018quadriflow} at the same face budget, shown in red, none of the strips traced from the same places closes.}
\captionsetup{hypcap=true}
\label{fig:teaser}

\end{center}

\begin{abstract}
Retopology, which rebuilds a dense surface as a clean quad mesh whose edge loops follow its shape and deformation, is an essential but still largely manual step in 3D content creation. Traditional field-aligned remeshing methods align quads with curvature and sharp features, but they overlook how the surface will deform. Recent learning-based methods generate artist-like meshes directly, yet they are limited by the scarcity of quad data and resort to synthetic quad meshes, which lack high-level semantic information such as closed edge loops. To address these limitations, we introduce QuadLoom, to our knowledge the first agent for retopology, which exploits the artistic knowledge of large language models (LLMs) to build artist-style quad meshes without any training. Since LLMs are still insensitive to scale, an image model first sketches the intended edge flow over renders of the input, which is converted into an ordered plan of modeling operations. Following the plan, an LLM agent builds the mesh region by region with artist-style modeling tools, and each round is verified by an independent critic and deterministic checks on validity and shape fidelity. Furthermore, we construct RetopoBench to evaluate retopology against artist meshes. Experiments on generated meshes demonstrate that QuadLoom outperforms seven field-based and generative baselines in edge-flow quality.
\end{abstract}

\section{Introduction}
\label{sec:intro}

Retopology, which rebuilds a dense and unstructured surface as a clean quad mesh, is an essential step in modern 3D content creation.
The quality of the resulting mesh largely depends on its \emph{edge flow}, \ie, the arrangement of edge loops and poles.
For instance, a face needs loops around the eyes and the mouth to blink and speak, a limb needs loops around its joints to bend, and poles should be hidden in regions with little deformation~\cite{dielen2021learning,marcias2013animation}.
However, scans, sculpts and the outputs of 3D generators~\cite{zhang2024clay,xiang2025trellis,li2025triposg} have no such structure, and retopology still relies on manual artist work, which is expensive and difficult to scale.

To automate this process, field-aligned remeshing methods~\cite{bommes2009miq,jakob2015instant,huang2018quadriflow,pietroni2021quadwild} were developed, which align quads with curvature and sharp features.
However, where a surface will bend depends on its articulation, a property that is ``impossible to automatically extract from static meshes''~\cite{marcias2015datadriven}, while animation-aware methods~\cite{marcias2013animation,zhou2018nonrigid} require example poses that do not exist before rigging.

More recently, learning-based methods~\cite{chen2025meshanythingv2,liu2026quadgpt,zhou2026meshpro,li2026triflow} have been proposed to generate artist-like meshes directly.
However, these data-driven methods are fundamentally limited by the scarcity of quad data.
High-quality quad meshes are far scarcer than triangle meshes, \eg, 120K against 1.47M in~\cite{xu2026sato}.
To make up for the shortage, existing generative methods typically resort to synthetic quad data, obtained by merging triangles~\cite{liu2026quadgpt,zhou2026meshpro,zhang2026quadlink} or by automatic remeshing~\cite{chen2026topgen}.
Unfortunately, such non-native quad meshes lack sufficient high-level semantic information, such as closed edge loops, and no large-scale dataset annotates edge loops or density~\cite{wu2026production}.
As a result, these models learn the appearance of artist meshes rather than their function.

We argue that both families lack the knowledge that an artist brings, \ie, what the object is, where it will bend and how its loops should run.
Artists learn it from drawn topology guides~\cite{osipa2010stopstaring} and apply it by sketching: they draw strokes over a view, and the tool projects them onto the surface~\cite{takayama2013sketch,retopoflow}.
Our key observation is that large language models (LLMs) have also acquired such artistic knowledge.
However, they are still insensitive to scale, \eg, weak at placing vertices precisely and counting them~\cite{yang2024holodeck,xiao2026drawagent}, whereas image models can directly draw the intended edge flow on a view.
Therefore, we let models draw and judge in image space, while geometric tools place vertices on the surface and code checks what can be measured.

To this end, we propose \method, a training-free multimodal agent that retopologizes a dense mesh in a plan--build--check loop.
Specifically, an image model first sketches the intended edge flow over renders of the input, and a VLM converts the sketch into an ordered plan of single modeling operations, each located by landmarks and given a vertex count.
A tool-using agent then builds the mesh with typed tools that mirror artists' operations and snap each new vertex onto the surface, without calling any automatic remesher.
Since an unconstrained agent tends to fill large areas with regular grids or to script the whole mesh, we restrict it to one region per round and one element per call.
Note that a correct retopology looks the same as its input once shaded, so the appearance comparison adopted by existing Blender agents~\cite{yin2026viga,gu2025blendergym} is uninformative.
Instead, the builder and a separate VLM critic observe the wireframe over the input from fixed, gridded views, such that each issue is located by a view and a pixel.
Finally, as self-assessment tends to be lenient~\cite{li2026legoanything,pan2026selfreports}, a round is accepted only when both the critic and deterministic gates on validity and two-way shape fidelity pass.

Experiments show that QuadLoom significantly outperforms existing methods in quad mesh quality, especially in the construction of edge loops.
In summary, our main contributions are as follows.
\begin{itemize}[leftmargin=*,itemsep=1pt,topsep=2pt]
\item We propose \method, to our knowledge the first agent for retopology, which fully exploits the artistic knowledge of LLMs to produce artist-style quad meshes with well-arranged edge loops.
\item To address the insensitivity of LLMs to scale, we let an image model first sketch the plan of edge flow, which improves the scale accuracy of the LLM's actions.
\item We construct \bench, which evaluates retopology against artist meshes, and on which \method outperforms existing quad retopology methods.
\end{itemize}
\section{Related Work}
\label{sec:related}

\noindent{\textbf{{Automatic and interactive quad meshing.}}
Mixed-integer quadrangulation~\cite{bommes2009miq} and quantized global parametrization~\cite{campen2015qgp} cast quad meshing as field-aligned parametrization; Instant Meshes~\cite{jakob2015instant} and QuadriFlow~\cite{huang2018quadriflow} scale it up, QuadWild~\cite{pietroni2021quadwild} adds feature-driven patch layouts, and layout methods optimize patch structure directly~\cite{campen2012dualloops}; see~\cite{bommes2013survey} for a survey.
Direction fields learned from artist meshes~\cite{dielen2021learning}, neural and generated cross fields~\cite{dong2025neurcross,dong2025crossgen} and generated quad layouts~\cite{kong2026squadgen} improve the field or the layout, but intent still enters only through parameters, symmetry options or guide strokes~\cite{quadremesher}.
In CrossLift~\cite{decatur2026crosslift}, an image model draws quad patterns over renders, which are lifted to a cross field: a global parametrization still decides whether a loop closes and where poles fall, whereas our drawing becomes an ordered plan in which each loop is built by an explicit call and checked.
Closest to us are systems in which the user sketches the patch layout and the system fills it~\cite{takayama2013sketch,marcias2015datadriven}, a paradigm that \method automates, animation-aware quadrangulation~\cite{marcias2013animation,zhou2018nonrigid}, and interactive tools such as RetopoFlow~\cite{retopoflow}, whose operations our toolset mirrors.

\noindent{\textbf{{Learned mesh generation.}}
Autoregressive models decode meshes token by token~\cite{nash2020polygen,siddiqui2024meshgpt,chen2025meshanything,chen2025meshanythingv2,weng2025bpt,lionar2025treemeshgpt}, with preference or reinforcement fine-tuning for artist-like quality~\cite{zhao2025deepmesh,zhou2026meshpro}; recent work generates quad-dominant meshes~\cite{liu2026quadgpt,zhou2026meshpro,zhang2026quadlink,xu2026sato}, learns structural layouts and cross fields~\cite{chen2026topgen}, assembles local patches~\cite{xu2026meshmosaic} or predicts topology as a vector field~\cite{li2026triflow}.
These models learn the style of artist meshes rather than its function (\cref{sec:intro}), decode in one pass without checking or repairing a region, and are bounded in face count by their sequence length.

\begin{figure*}[t]
\centering
\includegraphics[width=\textwidth]{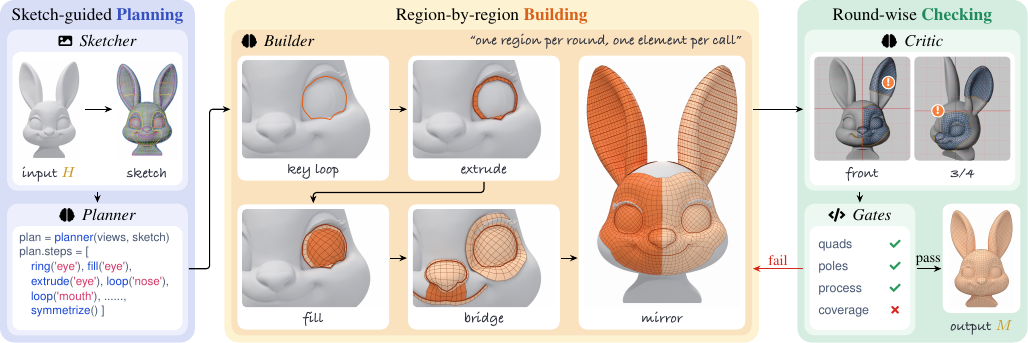}
\caption{\textbf{Overview of \method.}
\emph{Plan}: an image model sketches loops, poles and density over a render of the dense mesh $H$, and a VLM turns the sketch into ordered build steps.
\emph{Build}: a tool-using agent builds one region per round, one element per call, from the first key loop to the mirror.
\emph{Check}: an independent critic and deterministic gates judge each round on shared views of $M$ over $H$, their findings set the next round's task.}
\label{fig:overview}
\end{figure*}

\noindent{\textbf{{Agents for 3D content creation.}}
LLM and VLM agents write Blender code to edit scenes and materials, often inspecting renders~\cite{huang2024blenderalchemy,gu2025blendergym,yin2026viga,gupta2026materialapprentice}, model assets~\cite{lu2025ll3m}, arrange scenes through solvers and tool APIs~\cite{yang2024holodeck,sun2025layoutvlm,xia2026sage,kuang2026vulcan,noh2026editasact}, drive CAD software~\cite{mallis2025cadassistant}, assemble buildable structures~\cite{pun2025brickgpt} and draw 3D strokes~\cite{xiao2026drawagent}; benchmarks probe these abilities~\cite{gu2025blendergym,yang2026dreamhouse,liu2026harnessbench}.
MeshQuery~\cite{schouten2026meshquery} is closest in acting on an existing mesh: a VLM agent plans UV seams on a production quad mesh through a query language.
Two lessons recur: typed actions beat raw code~\cite{kuang2026vulcan,noh2026editasact}, and deterministic checks beat model judgment for correctness~\cite{pun2025brickgpt,xia2026sage}.
We carry both to the connectivity of a mesh built over an existing surface, where appearance-based verification fails because a correct result looks like its input.

\noindent{\textbf{{Grounding and verification.}}
Marks on images improve VLM grounding~\cite{yang2023som}, symbolic cues help more than raw pixels~\cite{janjua2026p2}, and models place objects poorly when they write coordinates directly~\cite{yang2024holodeck}: our planner names landmarks, and tools resolve a pixel of a gridded render on the surface by ray casting.
VLM judges~\cite{zheng2023judging,wu2024gpteval3d} must be checked against humans~\cite{gu2025blendergym}, and self-reports are poor verification~\cite{li2026legoanything,pan2026selfreports}: our acceptance requires metric gates and a critic distinct from the builder.

\section{\method}
\label{sec:method}

\subsection{Overview}
\label{sec:overview}

As shown in \cref{fig:overview}, \method consists of three stages coordinated by an orchestrator, and all geometric operations are executed in a single headless Blender~\cite{blender} process.
In the planning stage, which runs only once, an image model that we call the sketcher draws the intended edge flow over renders of $H$, and a VLM planner converts the sketches into ordered build steps.
Subsequently, in the building stage, a tool-using agent called the builder constructs one region of the plan per round with an artist's toolset, placing a single element in each call.
After every round, a VLM critic and a set of deterministic gates check the new region together with the whole mesh, and their findings are turned into the task of the next round.
Since the builder and the critic have to refer to the same positions on the surface, both of them observe the mesh through a shared set of fixed views that overlay $M$ on $H$, so that a pixel position read from an image always maps back to the same point on the surface.

In this way, a judgment made on an image and a defect measured in 3D can both be acted on directly at the surface.
In the following, we describe the planning (\cref{sec:planning}), building (\cref{sec:building}),  and checking (\cref{sec:verify}) stages in detail.

\begin{figure*}[t]
\centering
\includegraphics[width=\textwidth]{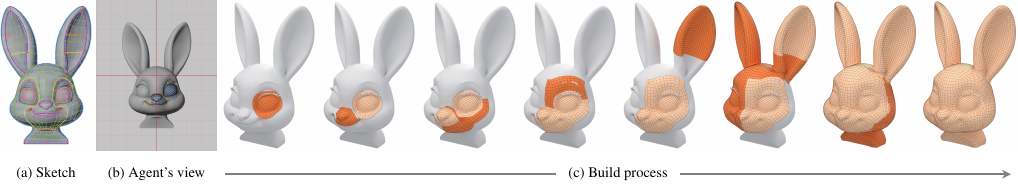}
\caption{\textbf{One run of \method} on a generated rabbit bust of 172k triangles.
(a)~The sketch.
(b)~A view shared by builder and critic: $M$ (blue) over $H$ (gray) with the coordinate grid; open edges are orange.
(c)~The mesh as the build proceeds, new faces in dark orange.
}
\label{fig:run}

\end{figure*}

\subsection{Sketch-guided Planning}
\label{sec:planning}

As discussed in \cref{sec:intro}, LLMs are still insensitive to scale and weak at placing and counting vertices precisely, whereas image models can directly draw the intended edge flow on a view.
Hence, we let an image model draw the edge flow before any geometry is built.
Specifically, as shown in \cref{fig:run}a, the sketcher edits a plain render of $H$ with thick strokes for the principal loops and red dots for the poles.
The strokes follow the conventions of artists, such as concentric rings around the eyes and mouth, loops around the joints and lines along muscles or panels, and the spacing between neighboring strokes indicates the intended density.
Note that the sketch only serves as a reference for the flow, and the sketcher neither counts nor places vertices.

Given the renders and the sketches, the planner then writes a build plan that specifies the object type, the symmetry mode, the target face count, the loops, poles and density, and a sequence of build steps.
Each step builds one element of one region, and it names the region, the move, its location, the view whose sketch shows it best and a vertex count, where the move is one of ring, contour, loop, strip, extrude, bridge, fill and symmetrize.
For instance, a step for an eye reads ``eye; ring; on the closed eyelid of the $+x$ eye, just inside the lid crease; front view; 24 vertices''.
Locations are described by landmarks in words, which the builder later finds on its own renders.
Moreover, the steps follow the order in which an artist works, defining the loops first and then adding growth, connections and fills, and the vertex counts are chosen such that the later bridges and fills can be formed.
The face budget $F$ further determines a target edge length $\ell^{*} = \sqrt{A_H / F}$, which sets the size of rings, strips and extrusion steps.
Under mirror symmetry, only the $+x$ half is built and then mirrored with \tool{symmetrize}.
\subsection{Building with an Artist's Toolset}
\label{sec:building}

The builder is a tool-using agent that runs in a ReAct loop~\cite{yao2023react} with native function calling.
Its system prompt describes how artists work, namely defining the key loops first, then extruding and bridging from them, and finally filling, welding, relaxing and mirroring the mesh.
Its first message contains the plan, the sketches and the task of the current round.
Since element indices change with every edit, each turn executes exactly one tool call and returns its observation either as text or as a render.
A round ends when the builder calls \tool{finish} with a summary of what it has built and which chains are still open.

We observe that a builder without constraints tends to pave large grids or to script whole regions at once.
Hence, we fix the granularity of construction at two levels.
First, each round builds a single region of the plan in order, starting from its defining loops.
Second, each editing call places a single element, which can be one ring, contour, loop or strip, one extrusion of a few rows, one bridge or one fill.
Rather than relying on the prompt alone, we enforce this rule by code.
Specifically, the orchestrator measures what each editing call adds, and a call that adds more than $\max(128,\, 0.04F)$ faces, or a \tool{run_python} call that adds more than two faces or four vertices, is reported to both the builder and the critic and fails the process gate of \cref{sec:verify}.

\begin{table}[t]
\caption{\textbf{Toolset.} The builder's 24 tools in five groups.}
\label{tab:tools}
\centering
\footnotesize
\setlength{\tabcolsep}{3pt}
\begin{tabular}{@{}llp{0.46\linewidth}@{}}
\toprule
Group & Tool & Description \\
\midrule
Key loops & \tool{add_contour} & loop around a tubular part \\
 & \tool{add_ring} & ring around an eye or mouth \\
 & \tool{add_loop} & loop along a path \\
 & \tool{add_strip} & strip of quads along a path \\
\midrule
Growing & \tool{extrude_chain} & rows of quads from a chain \\
 & \tool{bridge_chains} & quads between two chains \\
 & \tool{fill_chain} & quad patch in a closed hole \\
 & \tool{add_quad} & single quad \\
\midrule
Editing & \tool{merge_by_distance} & welds open-edge vertices \\
 & \tool{move_vertex} & moves and snaps a vertex \\
 & \tool{delete_region} & deletes the faces in a ball \\
 & \tool{relax} & smooths interior vertices \\
 & \tool{symmetrize} & mirrors the built half \\
\midrule
Observing & \multicolumn{2}{p{0.815\linewidth}@{}}{\raggedright\tool{get_stats}, \tool{shape_check}, \tool{render}, \tool{pick_points}, \tool{bounds}, \tool{chains}, \tool{chain_points}} \tabularnewline
Control & \multicolumn{2}{p{0.815\linewidth}@{}}{\raggedright\tool{checkpoint}, \tool{rollback}, \tool{run_python}, \tool{finish}} \tabularnewline
\bottomrule
\end{tabular}
\end{table}

To support this workflow, the builder is equipped with 24 typed tools in five groups, which are listed in \cref{tab:tools} and most of which mirror a tool of RetopoFlow~\cite{retopoflow}.
All tools are implemented with bmesh and create vertices and faces directly, without invoking any automatic remesher.
Unlike an artist working in an interactive viewport, the builder specifies every operation through textual arguments, so we adopt four designs that make the tools usable by a model.
First, every new vertex is snapped to $H$, with rays and normals that remain stable at thin walls such as ears.
Second, since chain indices change with every edit, an open chain, which serves as the handle of the builder, can be referenced by any point near it.
Third, before acting, the tools check the vertex counts required for quad meshing, namely equal counts for a bridge and an even count for a fill, where the fill is realized as a Coons patch~\cite{coons1967surfaces}.
Fourth, a bad argument or a Blender error is returned as an observation, so that the builder can correct its next call.

\subsection{Round-wise Checking}
\label{sec:verify}

After each round, the orchestrator computes the metrics, renders $M$ over $H$ from the fixed views and snapshots the mesh.
The critic is a VLM that takes no part in building, and it receives the sketches, the current renders, all metrics, the plan and the build log of the round.
It first judges the process, and a round that paved a large patch, built geometry with \tool{run_python} or touched more than one region fails and is to be rolled back.
It then judges the mesh built so far, checking whether the loops follow the plan and the form, whether deforming regions have concentric loops, whether the poles are few and well placed, and whether spirals, zigzags, overlaps, folds, slivers, density jumps or a changed silhouette appear.
Finally, the critic returns a verdict \texttt{passed}, a score from 0 to 10, the region to build next and a list of issues, each of which carries its severity, region, view, position $(x, y)$, problem and fix.

\begin{table}[t]
\caption{\textbf{Gates.} $D$: bounding-box diagonal of $H$; $\bar\ell$: mean edge length of $M$.}
\label{tab:gates}
\centering
\footnotesize
\setlength{\tabcolsep}{3pt}
\begin{tabular}{@{}lp{0.5\linewidth}l@{}}
\toprule
Metric & Definition & Gate \\
\midrule
Coverage & share of up to 3,000 vertices of $H$ within $\max(0.5\bar\ell, 0.003D)$ of $M$ & $\ge 0.97$ \\
Quad ratio & quads / faces & $\ge 0.97$ \\
Pole ratio & interior vertices of valence $\ne 4$ / vertices & $\le 0.10$ \\
Non-manifold & edges with more than two faces & $= 0$ \\
Deviation & max distance from face centers of $M$ to $H$, over $D$ & $\le 0.015$ \\
Open chains & boundary and loose chains of $M$ & $\le$ openings of $H$ \\
\midrule
Chamfer & mean of the mean distances $M \to H$ and $H \to M$, over $D$ & $\le 0.005$ \\
HD95 & larger 95th-percentile distance of the two directions, over $D$ & $\le 0.01$ \\
Normals & mean $|\cos|$ between the normals of matched samples & $\ge 0.85$ \\
\midrule
Process & editing calls that break the rules of \cref{sec:building} & $= 0$ \\
\bottomrule
\end{tabular}
\end{table}

Besides the judgment of the critic, the quantities in \cref{tab:gates} are measured by code.
Among them, coverage and deviation are one-sided, so a mesh can lie on $H$ and still cut across a concavity or flatten a ridge.
Hence, the shape gates measure the samples of each surface against the other in both directions.
When these gates fail, the metrics list the patches of $H$ with the worst local HD95, and each patch is reported with a view, a pixel position and a label that tells whether $M$ leaves the surface there, marked as \emph{off}, or misses a form of $H$, marked as \emph{missed}.
In addition, the builder can call \tool{shape_check} to measure a single spot densely.

Combining the two judges, round $k$ is accepted if and only if
\begin{equation}
\mathrm{accept}_k = \mathrm{passed}_k \wedge \textstyle\bigwedge_{g \in \mathcal{G}} \big[ m_g(M_k) \bowtie_g \theta_g \big],
\label{eq:accept}
\end{equation}
where gate $g$ compares metric $m_g$ with threshold $\theta_g$, so that the critic and the gates cannot override each other.
Otherwise, the task of the next round lists the issues of the critic by severity together with their views and pixel positions, followed by the region to build next and one line for each failed gate that names the largest uncovered regions or the worst patches.
The task also contains the summaries of the last six rounds, which keep the builder oriented.
The run stops when a round is accepted or after 25 rounds, and the orchestrator always exports the current mesh.
\section{\bench}
\label{sec:bench}

To evaluate retopology against the work of artists, we construct \bench from public artist quad meshes~\cite{makehuman,mblab,li2020ict,crane2026models,khronosgltf,nasa3d}, which cover characters and creatures, smooth objects and hard-surface parts at different levels of complexity.
For each artist mesh, we create tasks under several face budgets relative to its face count.
Every task requires a quad mesh that keeps the boundary loops of the ground truth, and where they apply, the tasks further require mirror symmetry, sharp features and closed loops around landmarks such as elbows, knees, eyes and mouths.

Note that the edge flow of the artist must not leak into the input, since a method could otherwise recover the ground truth by simply following the input edges.
Hence, we remesh every artist mesh into a smooth and dense triangle mesh as the input.
Such an input keeps the shape of the artist mesh but none of its edge flow, and it resembles the high-poly meshes produced by 3D generative models and digital sculpting.

For evaluation, a result is regarded as valid if it is a manifold quad mesh that keeps the boundary loops, meets the face budget and stays close to the input surface.
Beyond validity, we measure the geometric accuracy, the topological quality and the behavior under Catmull--Clark subdivision~\cite{catmull1978}.
Each metric is normalized per task between a naive voxel remesh and the artist mesh, and the normalized metrics are averaged into the \emph{RetopoScore}.
Moreover, we count the constraints that each result satisfies, where a landmark loop is counted only if it is closed and winds around the landmark.
\section{Experiments}
\label{sec:exp}

\begin{figure*}[t]
\centering
\resizebox{\textwidth}{!}{\begin{tikzpicture}[x=1cm,y=1cm]
  \input{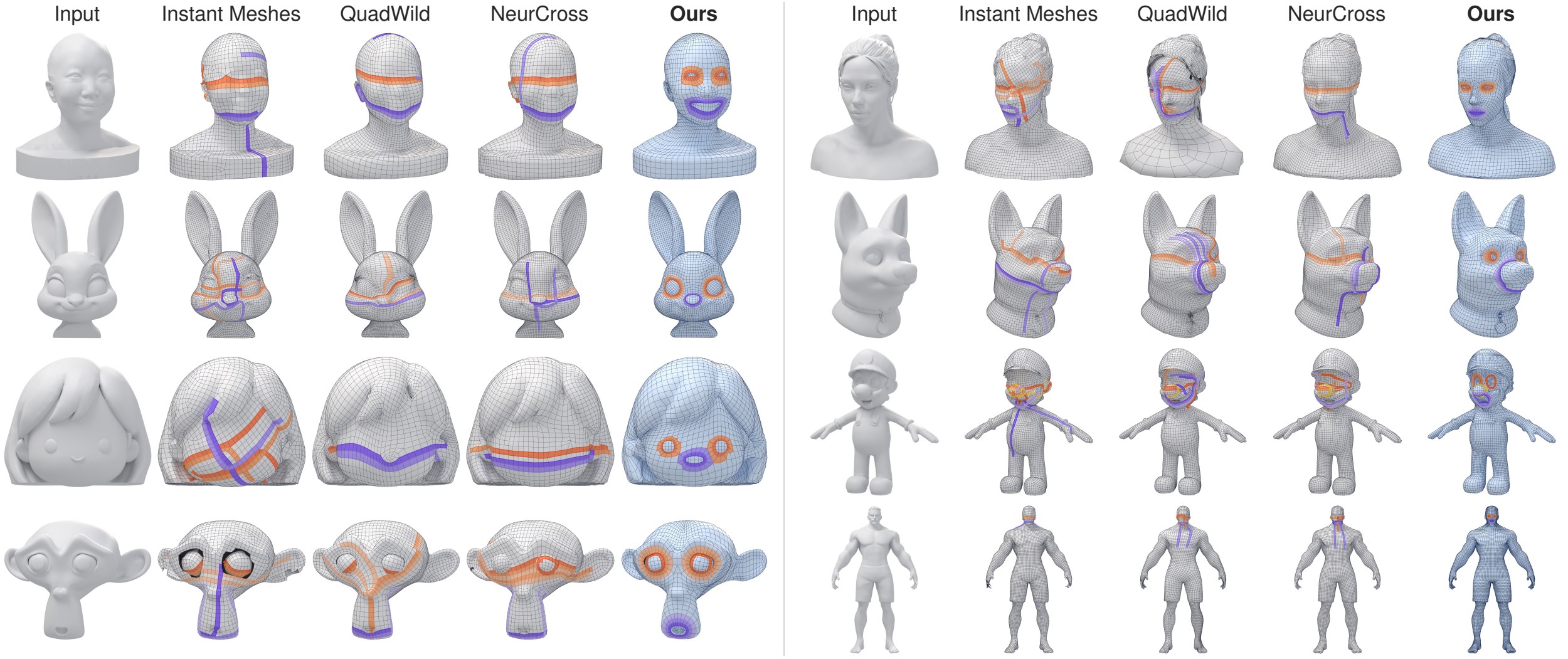}\cmptwocol
  \def\cmprow#1{\img{0}{fig/d_#1_in_f.jpg}%
    \panel{1}{#1}{instantmeshes_hl}\panel{2}{#1}{quadwild_hl}\panel{3}{#1}{neurcross_hl}\panel{4}{#1}{ours_hl}}
  \def\cmphdr{\colhdr{0}{Input}\colhdr{1}{Instant Meshes}\colhdr{2}{QuadWild}\colhdr{3}{NeurCross}\colhdr{4}{\textbf{Ours}}}
  \cmphdrs
  \cmppair{smile_bust}{female_bust}\cmppair{rabbit}{dog}\cmppair{chibi_head}{mario}
  \cmppair{suzanne}{muscular_male}
  \cmprule
\end{tikzpicture}%
}
\caption{\textbf{Comparison with field-based remeshers.}
On our meshes, the loops around the eyes (orange), mouth (purple) and nose (yellow) all close.
On Instant Meshes~\cite{jakob2015instant}, QuadWild~\cite{pietroni2021quadwild} and NeurCross~\cite{dong2025neurcross}, the strips from the same places do not form closed loops. \faSearch\enspace\textit{Zoom in for details.}}
\label{fig:qualitative}
\end{figure*}

\begin{figure*}[t]
\centering
\resizebox{\textwidth}{!}{\begin{tikzpicture}[x=1cm,y=1cm]
  \input{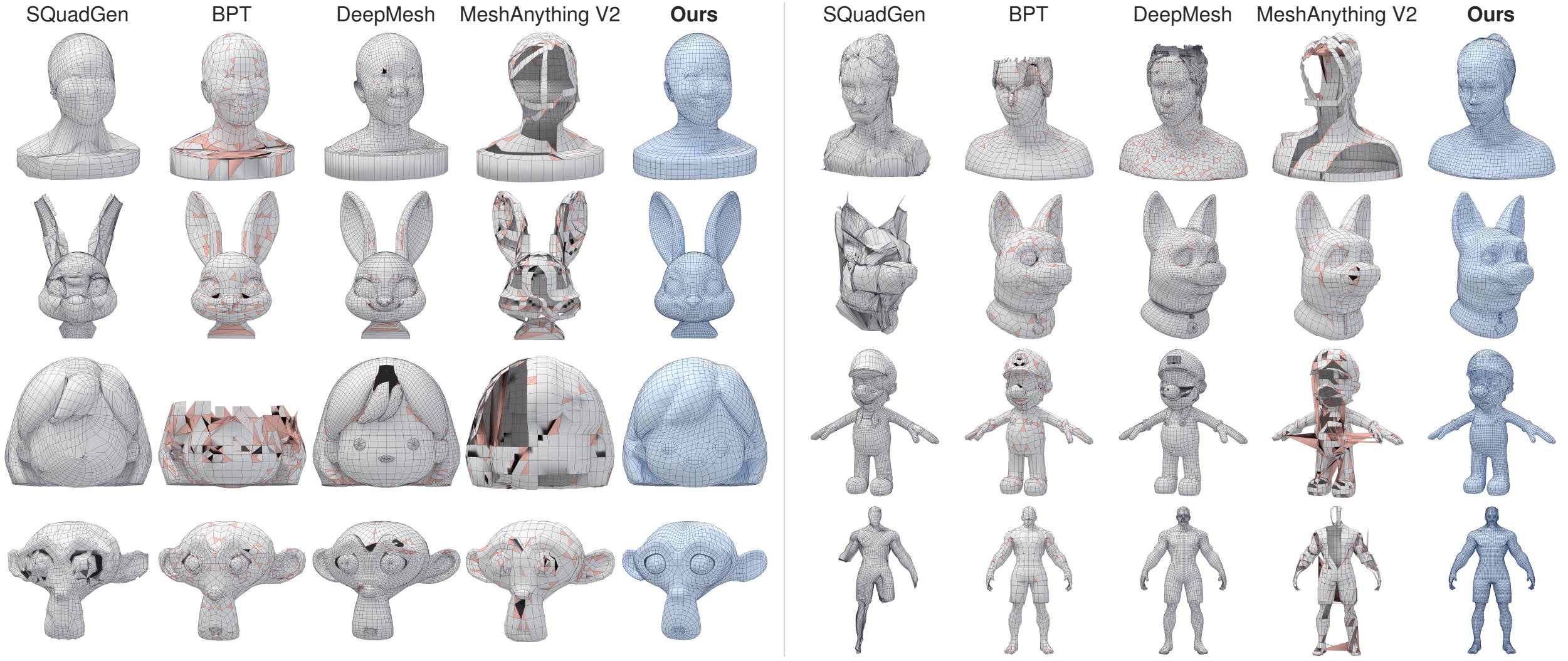}\cmptwocol
  \def\cmprow#1{%
    \panel{0}{#1}{squadgen}\panel{1}{#1}{bpt}\panel{2}{#1}{deepmesh}\panel{3}{#1}{meshanythingv2}\panel{4}{#1}{ours}}
  \def\cmphdr{\colhdr{0}{SQuadGen}\colhdr{1}{BPT}\colhdr{2}{DeepMesh}\colhdr{3}{MeshAnything V2}\colhdr{4}{\textbf{Ours}}}
  \cmphdrs
  \cmppair{smile_bust}{female_bust}\cmppair{rabbit}{dog}\cmppair{chibi_head}{mario}
  \cmppair{suzanne}{muscular_male}
  \cmprule
\end{tikzpicture}%
}
\caption{\textbf{Comparison with generative methods}.
\method returns an all-quad mesh on every input, closed wherever the input is closed.
The outputs of SQuadGen~\cite{kong2026squadgen}, BPT~\cite{weng2025bpt}, DeepMesh~\cite{zhao2025deepmesh} and MeshAnything~V2~\cite{chen2025meshanythingv2} fold, have holes, miss parts or keep triangles after merging (red). \faSearch\enspace\textit{Zoom in for details.}}
\label{fig:qualitative-gen}
\end{figure*}

\subsection{Setup}
\label{sec:setup}

\noindent{\textbf{Implementation.}}
The sketcher is Gemini 3.1 Flash Image, planner and critic are Gemini 3.1 Pro, and the builder is Claude Opus 5.5.
A run has at most 25 rounds and uses three views at $768^2$ pixels; every reasoning step, tool call, observation and verdict is logged to a replayable trace.

\noindent{\textbf{Baselines.}}
We compare with the two families that turn a dense mesh into a low-poly one without user input.
\emph{Field-based remeshers} output quads aligned with a cross field: Instant Meshes~\cite{jakob2015instant}, QuadWild~\cite{pietroni2021quadwild} and NeurCross~\cite{dong2025neurcross}, which optimizes a neural cross field per shape.
\emph{Generative methods} are trained on artist meshes: SQuadGen~\cite{kong2026squadgen} generates a quad layout, and BPT~\cite{weng2025bpt}, DeepMesh~\cite{zhao2025deepmesh} and MeshAnything~V2~\cite{chen2025meshanythingv2} generate triangles.
Following recent quad generators~\cite{liu2026quadgpt,zhou2026meshpro,zhang2026quadlink}, whose weights are not released, we merge these triangles into quads with the operator of~\cite{zhang2026quadlink}.

\noindent{\textbf{Metrics.}}
We report the two-sided Chamfer (CD) and Hausdorff (HD) distance to the input, the quad ratio (QR), the broken ratio (BR)~\cite{zhou2026meshpro} and a user study (US, \cref{sec:human}), recomputed for every method.
To measure edge flow, we add the share of irregular interior vertices (Irr.) and, building on the loop simplicity of~\cite{kong2026squadgen}, the share of the surface on simple closed loops (Loop); against the artist's mesh, we add the F-score of pole positions (Pole) and the mean angle to the artist's edge directions (Flow).

\noindent{\textbf{Protocol.}}
Every method receives the same dense mesh; generators sample point clouds from it as their releases prescribe.
The target face count is that of \method's result on generated meshes and of the artist's mesh on \bench: field-based remeshers are tuned towards it through their density parameter, SQuadGen's layout is refined to it with edge loops, and the triangle generators, which take no count, are reported at the size they emit.
Generators are sampled three times with fixed seeds and averaged; \method runs three times.

\begin{table}[t]
\caption{\textbf{Quantitative comparison on RetopoBench.} \#F: mean face count; CD and HD in $10^{-3}D$; BR, QR, Irr.\ and Loop in percent.}
\label{tab:main}
\centering
\footnotesize
\setlength{\tabcolsep}{3.1pt}
\begin{tabular}{l ccccccc }
\toprule

Method & \#F & CD$\downarrow$ & HD$\downarrow$ & BR$\downarrow$ & QR$\uparrow$ & Irr.$\downarrow$ & Loop$\uparrow$   \\
\midrule
\multicolumn{8}{@{}l}{\emph{Field-based remeshers}} \\
Instant Meshes~\cite{jakob2015instant} & 6.0k & \first{0.66} & \second{25.7} & \first{0.0} & \first{100} & 6.4 & 3.0   \\
QuadWild~\cite{pietroni2021quadwild} & 8.7k & 1.12 & \first{18.4} & \first{0.0} & \first{100} & \third{4.8} & \second{16.5}    \\
NeurCross~\cite{dong2025neurcross} & 6.1k & \third{0.78} & 30.4 & \first{0.0} & \first{100} & \second{3.2} & 5.9  \\
\multicolumn{8}{@{}l}{\emph{Generative methods}} \\
SQuadGen~\cite{kong2026squadgen} & 6.0k & 7.45 & 78.4 & 55.6 & \first{100} & 5.5 & \third{12.5}   \\
BPT~\cite{weng2025bpt} & 1.8k & 9.54 & 120.6 & 44.4 & 72.2 & 31.1 & 2.7   \\
DeepMesh~\cite{zhao2025deepmesh} & 10.2k & 9.28 & 88.3 & 44.4 & 85.8 & 13.1 & 7.3    \\
MeshAnything V2~\cite{chen2025meshanythingv2} & 1.2k & 5.94 & 79.1 & 88.9 & 77.5 & 17.3 & 2.4   \\
\midrule
Ours & 6.1k & \second{0.72} & \third{28.9} & \second{11.1} & \first{100} & \first{2.9} & \first{43.0}  \\

\bottomrule
\end{tabular}
\end{table}

\subsection{Main Results}
\label{sec:main}

As shown in \cref{fig:qualitative}, we first compare \method with the field-based remeshers. Every quad strip of our meshes is a closed loop, and we color the 61 loops around the eyes, mouths and noses.
The field-based meshes are regular and follow the curvature, but their strips rarely close and instead run across the face or down the neck.
This is because a cross field is determined by the curvature of the surface, whereas the place where a loop closes depends on the parts of the shape.
QuadWild, which traces a patch layout over the whole surface, closes more strips than Instant Meshes and NeurCross, but its patches still follow the sharp features rather than the parts that will deform.
This indicates that the edge flow of an artist cannot be recovered from the geometry alone and requires knowledge about the shape, which the language model provides in \method.

We then compare \method with the generative methods.
As shown in \cref{fig:qualitative-gen}, \method returns an all-quad mesh on all eight shapes, closed wherever the input is closed, whereas the generative methods reproduce the local look of artist meshes but often fail to produce a valid mesh.
SQuadGen folds on the ears of the rabbit, the dog and the bust with hair, and the triangle generators ignore the target face count and return open meshes with missing parts and remaining triangles on almost every shape.
These failures concentrate on thin, long or detailed parts, where many generated tokens have to stay consistent with each other.
Trained on scarce quad data with a bounded sequence length, these models accumulate errors that cannot be corrected once generated, whereas \method checks every region against the input before building the next one.

As reported in \cref{tab:main}, three observations can be made from the quantitative results.
First, the two families of baselines sit at opposite ends.
The field-based remeshers are accurate and always valid but rarely form loops, whereas the generative methods are often broken and far from the input.
\method is the only method that combines a valid mesh with closed loops over a large part of the surface.
Second, a regular mesh is not necessarily a well-organized one.
NeurCross has almost as few irregular vertices as ours, yet only a small part of its surface lies on closed loops, which shows that the field-based methods pursue the regularity of each vertex but cannot organize the strips into loops, so that even their most regular mesh lacks the edge flow of an artist.
Third, our meshes are slightly farther from the input than those of the field-based remeshers, since \method, like an artist, spends edges on the loops around the features rather than on approximating the surface as closely as possible.
This small loss in accuracy is the cost of the structure, and it remains far below the error of the generative methods.

\subsection{Ablations}
\label{sec:ablation}

\begin{figure}[t]
\centering
\resizebox{0.6\linewidth}{!}{\begin{tikzpicture}[x=1cm,y=1cm]
  \input{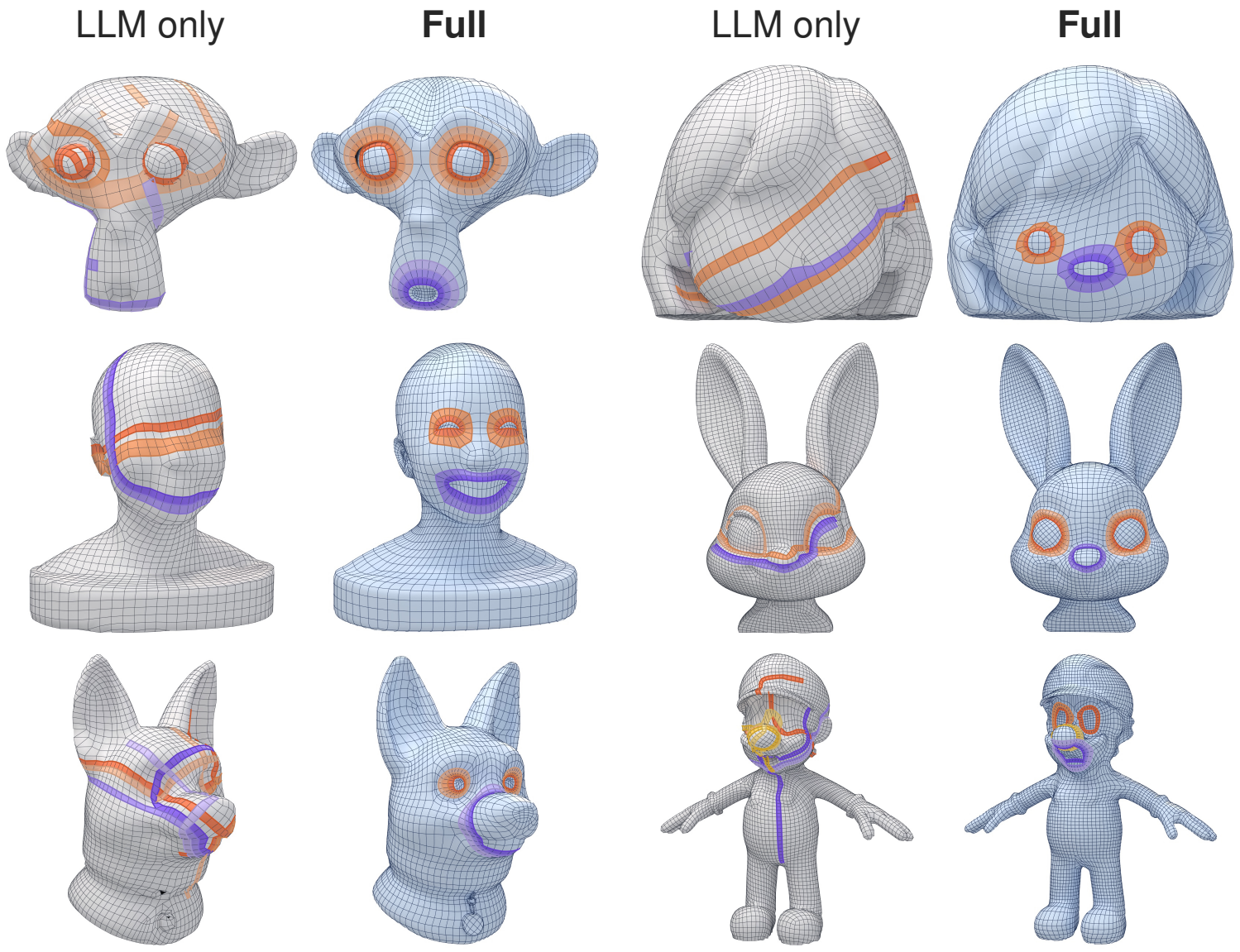}
  \expandafter\def\csname cmpasp-suzanne\endcsname{0.8072}%
  \def\p{1.995}\def\g{0.03}\def\cg{0.215}\def\rg{0.08}%
  \tikzset{hdr/.append style={font=\sffamily\fontsize{7}{8}\selectfont}}
  \pgfmathsetmacro\ablx{2*\p+\g+\cg}%
  \def\ablside#1#2{\def\cmpx{#1}\pgfmathsetmacro\ph{\p*\csname cmpasp-#2\endcsname}\pgfmathsetmacro\cmpdy{0.5*(\ablrh-\ph)}%
    \panel{0}{#2}{quadriflow_hl}\panel{1}{#2}{ours_hl}}
  \def\ablrow#1#2{\pgfmathsetmacro\ablrh{\p*max(\csname cmpasp-#1\endcsname,\csname cmpasp-#2\endcsname)}%
    \pgfmathsetmacro\cury{\cury-\rg-\ablrh}\ablside{0}{#1}\ablside{\ablx}{#2}}
  \def\ablhdr#1{\def\cmpx{#1}\colhdr{0}{LLM only}\colhdr{1}{\textbf{Full}}}
  \ablhdr{0}\ablhdr{\ablx}
  \def\cury{-0.04}
  \ablrow{suzanne}{chibi_head}\ablrow{smile_bust}{rabbit}\ablrow{dog}{mario}
\end{tikzpicture}%
}
\caption{\textbf{Ablation.} With the agent (Full), the loops around the eyes, mouth and nose all close (colors as in \cref{fig:qualitative}). Without it, the language model calls QuadriFlow~\cite{huang2018quadriflow} (LLM only), on which only one of the 46 strips from the same places closes.}
\label{fig:ablation}
\end{figure}

\Cref{fig:ablation} and \Cref{tab:main_ablation} removes the two parts that carry the method, with the same models and inputs.
\emph{Without our tools and review rounds}, the language model, given the dense mesh, the face budget and Blender, calls the built-in QuadriFlow remesher~\cite{huang2018quadriflow}: the mesh is regular, but its quads run in bands across the face, and no loop closes around the eyes or the mouth.

\begin{table}[t]
\caption{\textbf{Quantitative comparison on RetopoBench.} \#F: mean face count; CD and HD in $10^{-3}D$; BR, QR, Irr.\ and Loop in percent.}
\label{tab:main_ablation}
\centering
\footnotesize
\begin{tabular}{l ccccccc }
\toprule
Method & \#F & CD$\downarrow$ & HD$\downarrow$ & BR$\downarrow$ & QR$\uparrow$ & Irr.$\downarrow$ & Loop$\uparrow$   \\
\midrule
LLM only & 6.1k & 0.71 & 25.5 & 0.0 & 100 & 4 & 1.4   \\
w/o plan & 8.7k & 1.12 & 37.2 & 29.3 & 100 & 5.4 & 8.9    \\
Full & 6.1k & 0.72 & 28.9 & 11.1 & 100 & 2.9 & 43.0   \\
\bottomrule
\end{tabular}
\end{table}
\subsection{Animation}
\label{sec:anim}

\begin{table}[t]
\caption{\textbf{Animation} of the monkey in \cref{fig:anim}. Shear: mean change of the corner angles of the deforming quads. Align: mean angle between their edges and the direction of the largest stretch. Both in degrees. Bad: share of these quads left with a corner below $30^\circ$ or above $150^\circ$, in percent.}
\label{tab:anim}
\centering
\footnotesize
\setlength{\tabcolsep}{2.6pt}
\begin{tabular}{@{}l cc cc cc@{}}
\toprule
 & \multicolumn{2}{c}{Shear$\downarrow$} & \multicolumn{2}{c}{Align$\downarrow$} & \multicolumn{2}{c}{Bad$\downarrow$} \\
\cmidrule(lr){2-3}\cmidrule(lr){4-5}\cmidrule(l){6-7}
Pose & Ours & QuadriFlow & Ours & QuadriFlow & Ours & QuadriFlow \\
\midrule
Blink & \textbf{15.1} & 27.1 & \textbf{10.2} & 12.6 & \textbf{13.8} & 23.6 \\
Half blink & \textbf{9.3} & 14.7 & \textbf{9.5} & 13.3 & \textbf{6.0} & 13.0 \\
Surprise & \textbf{7.3} & 9.2 & \textbf{12.4} & 17.4 & \textbf{1.9} & 2.0 \\
Ear flap & \textbf{5.1} & 5.7 & \textbf{11.1} & 15.5 & \textbf{0.0} & 3.2 \\
Muzzle sway & \textbf{5.4} & 6.4 & \textbf{14.5} & 20.3 & \textbf{0.0} & 0.0 \\
\bottomrule
\end{tabular}
\end{table}

\begin{figure*}[t]
\centering
\resizebox{\textwidth}{!}{\input{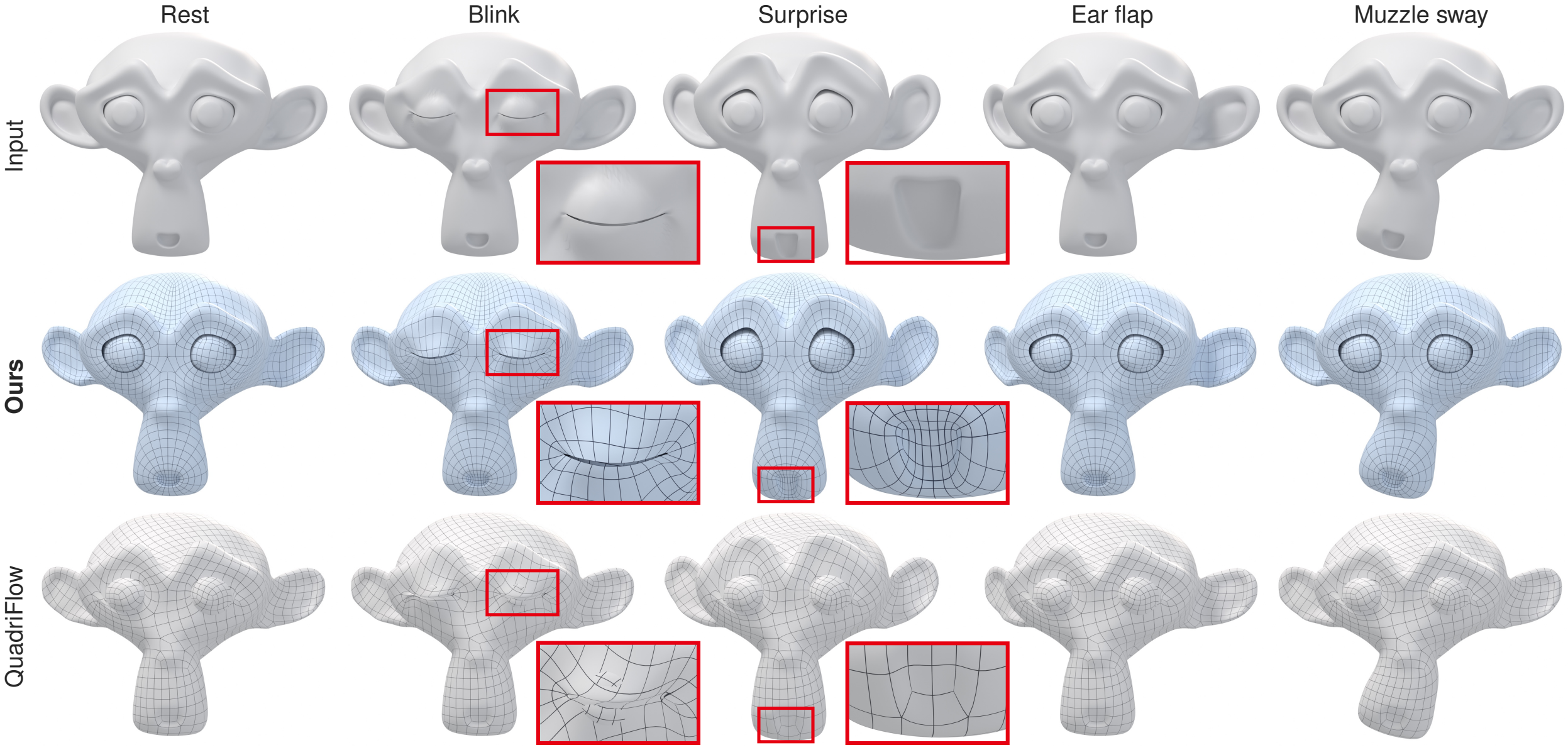}}
\caption{\textbf{Animating the result.}
One expression rig, defined on the input alone, drives the input, our mesh (2,018 quads) and that of QuadriFlow~\cite{huang2018quadriflow} (1,947 quads); the insets magnify the red boxes.
On our mesh, the eyelids close along one loop and the loops around the mouth open with it, whereas on the mesh of QuadriFlow the eye crumples and the mouth hardly opens.}
\label{fig:anim}
\end{figure*}

To examine whether our edge flow supports deformation, we animate the monkey of \cref{fig:ablation} with one expression rig, which is defined on the dense input alone and applied to the input, our mesh and that of QuadriFlow without any tuning.
As shown in \cref{fig:anim}, our mesh reproduces every pose of the input, since its loops around the eyes and the mouth carry the motion, whereas the edges of QuadriFlow cross the eyelids and its mesh crumples when the eyes close.

\Cref{tab:anim} further measures the shear of the deforming quads, the deviation of their edges from the direction of the largest stretch and the share of badly shaped quads, denoted as Shear, Align and Bad, respectively.
Our advantage is most pronounced on large and local motions such as the blink, where the quads of QuadriFlow shear much more and many more of them degenerate, and our edges also follow the stretch more closely when the eyes close, the brows rise and the ears flap.
This indicates that our loops follow the motion that an artist expects for each part, so that the edge flow built by \method directly benefits animation.

\subsection{User Study}
\label{sec:human}
\definecolor{usours}{HTML}{B7D0F4}
\definecolor{usbase}{HTML}{FBE3D4}
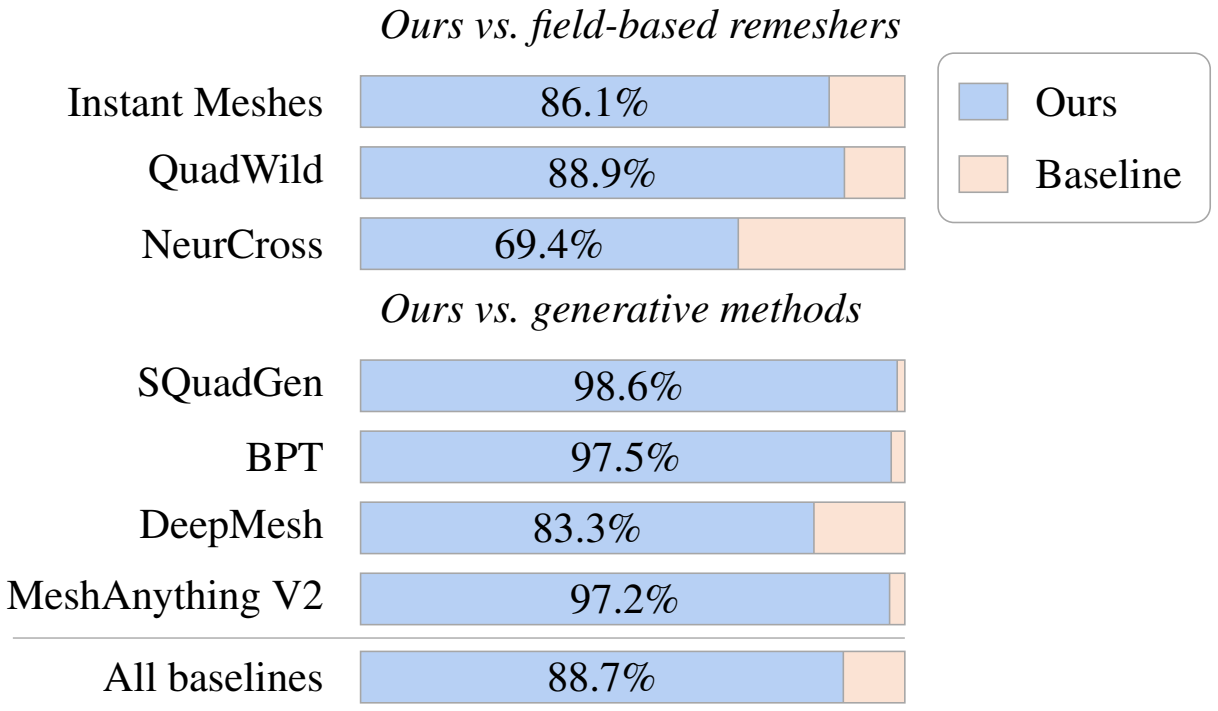
\begin{figure}[t]
\centering
\begin{tikzpicture}[x=1cm,y=1cm,font=\footnotesize]
  \def\usW{3.6}   %
  \def\usH{0.34}  %
  \newcommand{\usbar}[3]{%
    \node[anchor=east] at (-0.12,-#1*0.47) {#2};
    \fill[usbase] (0,-#1*0.47-\usH/2) rectangle (\usW,-#1*0.47+\usH/2);
    \fill[usours] (0,-#1*0.47-\usH/2) rectangle (#3/100*\usW,-#1*0.47+\usH/2);
    \draw[black!35,line width=0.3pt] (0,-#1*0.47-\usH/2) rectangle (\usW,-#1*0.47+\usH/2);
    \draw[black!35,line width=0.3pt] (#3/100*\usW,-#1*0.47-\usH/2) -- (#3/100*\usW,-#1*0.47+\usH/2);
    \node[anchor=center] at (#3/200*\usW,-#1*0.47) {#3\%};
  }
  \node[anchor=west,font=\footnotesize\itshape] at (0,0.02) {Ours vs.\ field-based remeshers};
  \usbar{1}{Instant Meshes}{86.1}
  \usbar{2}{QuadWild}{88.9}
  \usbar{3}{NeurCross}{69.4}
  \node[anchor=west,font=\footnotesize\itshape] at (0,-4*0.47+0.02) {Ours vs.\ generative methods};
  \usbar{5}{SQuadGen}{98.6}
  \usbar{6}{BPT}{97.5}
  \usbar{7}{DeepMesh}{83.3}
  \usbar{8}{MeshAnything V2}{97.2}
  \draw[black!30,line width=0.3pt] (-2.3,-8.55*0.47) -- (\usW,-8.55*0.47);
  \usbar{9.1}{All baselines}{88.7}
  \begin{scope}[shift={(\usW+0.22,-1*0.47)}]
    \draw[black!35,rounded corners=3pt,line width=0.3pt] (0,0.32) rectangle (1.8,-0.80);
    \fill[usours] (0.14,0.12) rectangle (0.46,-0.12); \draw[black!35,line width=0.3pt] (0.14,0.12) rectangle (0.46,-0.12);
    \node[anchor=west] at (0.52,0) {Ours};
    \fill[usbase] (0.14,-0.36) rectangle (0.46,-0.60); \draw[black!35,line width=0.3pt] (0.14,-0.36) rectangle (0.46,-0.60);
    \node[anchor=west] at (0.52,-0.48) {Baseline};
  \end{scope}
\end{tikzpicture}
\caption{\textbf{User study results.} Share of the comparisons in which the participants preferred the mesh of \method over that of each baseline.}
\label{fig:user}
\end{figure}
In our user study, our method received significantly higher ratings, consistently outperforming various quad-mesh retopology methods. We recruited 100 participants, each of whom completed 50 pairwise comparisons. As shown in \cref{fig:user}, human artists more frequently preferred our results in terms of quad-mesh quality.

\section{Conclusion}
\label{sec:conclusion}

Retopology is design under constraints.
By letting models draw and judge in pixels, tools place vertices on the surface and code check what can be measured, \method turns a sketch of edge flow into a quad mesh one inspectable operation at a time, with closed loops where the surface deforms.
The verified trajectories it produces may supply the intent-labeled data that learned methods lack.

\noindent{\textbf{Limitations.}}
While \method builds the principal loops of a shape well, it is still not precise enough on fine structures such as nostrils and the folds of an ear, which cover only a small area of the fixed views. Moreover, since the builder and the critic have to inspect renders of the mesh repeatedly, a run consumes a large number of tokens. In future work, we plan to explore close-up views of such structures and more compact observations of the mesh.

{
  \small
  \bibliographystyle{ieeenat_fullname}
  \bibliography{main}
}

\maketitlesupplementary

\renewcommand{\thesection}{S\arabic{section}}
\renewcommand{\thetable}{S\arabic{table}}
\renewcommand{\thefigure}{S\arabic{figure}}
\renewcommand{\theequation}{S\arabic{equation}}
\renewcommand{\thealgorithm}{S\arabic{algorithm}}
\def\theHsection{S\arabic{section}}
\def\theHtable{S\arabic{table}}
\def\theHfigure{S\arabic{figure}}
\def\theHequation{S\arabic{equation}}
\def\theHalgorithm{S\arabic{algorithm}}
\setcounter{section}{0}
\setcounter{table}{0}
\setcounter{figure}{0}
\setcounter{equation}{0}
\setcounter{algorithm}{0}

In this supplementary material, we first summarize the main loop of \method in \cref{sec:supp-loop} and list the complete toolset in \cref{sec:supp-tools}.
We then describe the geometric operations behind the tools in \cref{sec:supp-geom}, the metrics and checks computed in every round in \cref{sec:supp-metrics}, and the orchestration in \cref{sec:supp-orch}.
Finally, we give the details of the experiments in \cref{sec:supp-bench}.

\section{Main loop}
\label{sec:supp-loop}

\Cref{alg:main} summarizes the main loop of \method.
Before planning, the orchestrator fixes the cameras from the bounding box of $H$, derives the target edge length $\ell^{*} = \sqrt{A_H / F}$ from the surface area $A_H$ and the face budget $F$, and estimates the mirror plane.
The sketcher then draws the edge flow over renders of $H$, and the planner turns the sketches into ordered build steps, each of which builds one element of one region.
If sketching fails, the planner works from the plain renders instead.
In every round, the builder works on the current task until it calls \tool{finish}, and the orchestrator logs what each of its editing calls adds to the mesh.
After the round, the orchestrator computes the metrics of the current mesh $M_k$, renders it over $H$ and takes a snapshot, and the critic reviews the round given the sketches, the renders, the metrics, the plan and the build log.
The run ends once the critic passes the round and all gates pass, the process gate included.
Otherwise, the next task combines the issues raised by the critic, the next region of the plan, the failed gates with their uncovered regions and worst patches, and the summaries of the last six rounds.
The current mesh is exported after at most 25 rounds, and it is also exported whenever an error occurs.

\begin{algorithm}[h]
\caption{\method}
\label{alg:main}
\small
\begin{algorithmic}[1]
\Require dense mesh $H$, face budget $F$
\State fix the cameras from the bounding box of $H$; $\ell^{*} \gets \sqrt{A_H / F}$; estimate the mirror plane
\State $S \gets \textsc{Sketcher}(\text{renders of } H)$ \Comment{plain renders if sketching fails}
\State $P \gets \textsc{Planner}(\text{renders}, S)$ \Comment{ordered build steps, one element of one region each}
\State $T \gets$ first task: build the first region of $P$
\For{$k = 1, \dots, 25$}
  \State run \textsc{Builder}$(P, S, T)$ until \tool{finish} \Comment{one call per turn; log what each editing call adds}
  \State compute the metrics of $M_k$; render $M_k$ over $H$; snapshot $M_k$
  \State $V_k \gets \textsc{Critic}(S, \text{renders}, \text{metrics}, P, \text{build log})$
  \If{$V_k$ passed \textbf{and} all gates pass, the process gate included} \textbf{break} \EndIf
  \State $T \gets$ issues of $V_k$ + next region + failed gates with uncovered regions and worst patches + last six summaries
\EndFor
\State export the current mesh \Comment{also on any error}
\end{algorithmic}
\end{algorithm}

\section{Toolset}
\label{sec:supp-tools}

\Cref{tab:supp-tools} lists all 24 tools of the builder together with their arguments, the RetopoFlow tool that each of them mirrors, and the number of times each tool was called in four runs of our system.
The tools fall into five groups.
The key-loop tools lay the loops that define a region, such as contours around the neck and the limbs or rings around the eyes and the mouth, and the growing tools extend the mesh from these loops by extrusion, bridging and filling.
The editing tools weld, move, delete, relax and mirror existing elements, the observing tools return measurements and renders of the current mesh, and the control tools take and restore snapshots, run inspection code and end the round.
Note that a chain can be referenced either by its index or by any nearby 3D point, and that the tools placing rings, loops and strips also accept a view together with pixel coordinates in place of 3D points.

\begin{table*}[t]
\caption{\textbf{The 24 tools of the builder.} Chains can be referenced by index or by any nearby 3D point, and the arguments written as $v{+}xy$ accept a view and pixel coordinates in place of 3D points. Calls counts the calls of each tool over four runs of our system, 4,528 in total.}
\label{tab:supp-tools}
\centering
\scriptsize
\setlength{\tabcolsep}{3pt}
\begin{tabular}{@{}llp{0.23\textwidth}p{0.38\textwidth}lr@{}}
\toprule
Group & Tool & Arguments & What it does & RetopoFlow & Calls \\
\midrule
\multirow{4}{*}{Key loops}
 & \tool{add_contour} & plane point, plane normal, $n$ & cuts $H$ with a plane and resamples the section into an $n$-vertex loop, \eg for necks, limbs and fingers & Contours & 163 \\
 & \tool{add_ring} & $n$, radius, center or $v{+}xy$, second radius, axis & circular or elliptic ring around a point, snapped by rays along $\pm$ the normal, \eg for eyes, mouth and nostrils & Contours & 8 \\
 & \tool{add_loop} & $n$, closed, points or $v{+}xy$ & $n$ vertices evenly along a path, \eg a stroke traced on a render where the sketch shows a loop & Strokes & 130 \\
 & \tool{add_strip} & segments, width, points or $v{+}xy$ & one-face-wide strip along a path, whose sides follow normal $\times$ tangent, \eg for brows and the jaw line & PolyStrips & 6 \\
\midrule
\multirow{4}{*}{Growing}
 & \tool{extrude_chain} & chain, steps, distance, range, toward, flip, smooth & rows of quads along the surface, spaced by the chain's mean edge length by default & -- & 125 \\
 & \tool{bridge_chains} & two chains, ranges, cuts & bridges two chains with equal counts, where cuts insert intermediate loops & Patches & 302 \\
 & \tool{fill_chain} & chain, span, offset & fills a closed hole with an even count $n$ by a Coons patch of span $\times$ ($n/2 -$ span) & Patches & 79 \\
 & \tool{add_quad} & four points & a single quad that reuses nearby vertices & PolyPen & 13 \\
\midrule
\multirow{5}{*}{Editing}
 & \tool{merge_by_distance} & distance & welds nearly touching open-edge vertices, by default within $0.3\bar\ell$ & -- & 16 \\
 & \tool{move_vertex} & near, to & moves the vertex nearest to a point and snaps it & Tweak & 1,401 \\
 & \tool{delete_region} & center, radius & deletes the faces and loose vertices inside a ball, so that the part can be rebuilt & -- & 26 \\
 & \tool{relax} & iterations, factor, center, radius & smooths interior vertices and re-snaps them, keeping open edges fixed & Relax & 241 \\
 & \tool{symmetrize} & axis, kept side, plane & mirrors the kept half across the estimated plane, welds the seam and keeps quads & Mirror & 7 \\
\midrule
\multirow{7}{*}{Observing}
 & \tool{get_stats} & -- & quad ratio, poles, open chains, edge-length spread, coverage with the largest uncovered regions, and the two-way shape match with the worst-fitting patches & -- & 128 \\
 & \tool{shape_check} & center or $v{+}xy$, radius & dense two-way shape match inside a sphere of default radius $D/10$ and its worst spots, each marked \emph{off} or \emph{missed} & -- & 24 \\
 & \tool{render} & views & $H$ in gray and $M$ in blue with black edges, orange open edges and a grid every 0.1, framed identically in every round & -- & 143 \\
 & \tool{pick_points} & view, $xy$ & maps pixel coordinates to surface points by \cref{eq:pick} and returns nothing on a miss & -- & 4 \\
 & \tool{bounds} & -- & bounding box of $H$ & -- & 3 \\
 & \tool{chains} & -- & open chains, each with its type, closedness, vertex count, reference point, center and length & -- & 249 \\
 & \tool{chain_points} & chain & ordered vertices of a chain, used to specify ranges & -- & 523 \\
\midrule
\multirow{4}{*}{Control}
 & \tool{checkpoint} & tag & snapshots $M$ & Undo & 138 \\
 & \tool{rollback} & tag & restores a snapshot, one of which is taken automatically after each round & Undo & 57 \\
 & \tool{run_python} & code & runs Blender Python with the tool library loaded for inspection and small local fixes, may not add geometry, and does not undo changes made before an error & -- & 664 \\
 & \tool{finish} & summary & ends the round with what was built, the remaining open chains and the unresolved issues & -- & 78 \\
\bottomrule
\end{tabular}
\end{table*}

\section{Geometric details}
\label{sec:supp-geom}

\subsection{Shared views and picking}
\label{sec:frame}

The models perceive the mesh only through renders, so a position in an image must always refer to the same point on the surface.
To this end, all renders are produced by the same orthographic cameras, which are determined by the bounding box of $H$ alone.
Specifically, denoting the center of the bounding box by $\mathbf{c}$ and its half-diagonal by $r$, we place each camera at a distance of $10r$ from $\mathbf{c}$ with an orthographic scale of $s = 2.2r$, and render the front, left and three-quarter views at a resolution of $768 \times 768$.
As the framing depends only on $H$, a pixel corresponds to the same surface point in all rounds.
As shown in \cref{fig:run}b, each render overlays $M$ in blue on $H$ in gray, with interior edges drawn in black and open edges in orange.
On top of it, a red grid with a spacing of 0.1 and its origin at the top left allows a model to read normalized coordinates $(x, y) \in [0,1]^2$ directly from the image.
To keep $M$ visible over $H$, its faces and edges are subdivided by a factor of 4, snapped to $H$ and lifted along the normal by $0.003r$ and $0.006r$, respectively, and all images are stored as JPEG at quality 88.

A point $(x, y)$ in view $v$ is mapped back to the surface through the orthographic ray
\begin{equation}
\mathbf{p}_v(x, y) = \mathbf{e}_v + s\,(x - \tfrac{1}{2})\,\mathbf{u}_v + s\,(\tfrac{1}{2} - y)\,\mathbf{w}_v + t\,\mathbf{d}_v, \quad t \ge 0,
\label{eq:pick}
\end{equation}
where $\mathbf{e}_v$ is the camera position, $\mathbf{u}_v$ and $\mathbf{w}_v$ are its right and up axes, $\mathbf{d}_v$ is its viewing direction and $s$ is the orthographic scale defined above.
The first hit of this ray on $H$, which is found with a BVH, is taken as the surface point.
Accordingly, the tools that place rings, loops and strips accept $(v, x, y)$ in place of 3D coordinates, and both the issues raised by the critic and the worst-fitting patches reported by the metrics are located in the same form.

\subsection{Snapping, normals and growing}

Every new vertex is snapped to the nearest surface point of $H$, which a BVH over $H$ in world coordinates returns.
Rings are the exception, since they cast rays in both directions along the normal so that they do not land on the far side of a thin wall.
New faces take the winding of their adjacent faces, and isolated faces follow the normal of $H$.

Since thin parts such as ears carry surfaces of opposite orientation within a small distance, a plain average of face normals can cancel out there.
We therefore estimate the normal at a point $p$ by averaging the faces within a radius $r$ with area weights capped at $\pi r^2$, keeping only the faces that lie roughly on the side of the normal $n_0$ of the nearest face, which is formulated as
\begin{equation}
\begin{aligned}
\hat n(p) &= \operatorname{normalize}\Big(\textstyle\sum_{f \in \mathcal{N}^{+}_r(p)} \min(A_f, \pi r^2)\, n_f\Big),\\
\mathcal{N}^{+}_r(p) &= \{ f \in \mathcal{N}_r(p) : n_f \cdot n_0 > -0.55 \}.
\end{aligned}
\end{equation}
In this way, the back of a thin sheet no longer cancels its front, and the estimate yields the bisector at creases sharper than about $60^\circ$.
Moreover, if the nearest face is tiny, with $A < 0.05\pi r^2$, and faces of the opposite orientation at the same depth outweigh the faces on the same side three to one, the nearest face is treated as a flipped sliver.

When a chain is extruded, its vertex $v_i$ grows along $d_i = \hat n(v_i) \times t_i$, where $t_i$ is the tangent of the chain.
The sign of $d_i$ is chosen so that the new rows grow away from the adjacent faces.
A chain without adjacent faces follows the \texttt{toward} argument instead, and a loose closed loop without this argument grows outward.
The default step equals the mean edge length of the chain, which yields nearly square faces.
Each new row then receives two passes of tangential Taubin smoothing~\cite{taubin1995signal} with $\lambda = 0.5$ and $\mu = -0.53$, which are skipped for closed chains with fewer than 12 vertices and for open chains with fewer than 5.
Vertices that advance less than half a step are reverted to their unsmoothed positions.

To bridge two closed loops $A$ and $B$ of $n$ vertices, we choose the offset $o$ and the direction $s$ that minimize the total distance between corresponding vertices,
\begin{equation}
(o^{*}, s^{*}) = \arg\min_{o,\; s \in \{\pm 1\}} \textstyle\sum_{i=0}^{n-1} \big\lVert A_i - B_{(o + s\,i) \bmod n} \big\rVert.
\end{equation}
For two open chains, the two pairings of their endpoints are compared instead.
The intermediate loops are interpolated between the two chains and snapped to $H$.
Note that a zipper bridge, whose chains share vertices, creates triangles at the shared vertices and reports them to the builder.
A fill splits a closed loop of $n$ vertices into four sides of lengths $a, b, a, b$ with $a + b = n/2$, and places the interior vertices with the bilinear Coons patch~\cite{coons1967surfaces}
\begin{equation}
\begin{aligned}
P(u,v) ={}& (1-v)B(u) + vT(u) + (1-u)L(v) + uR(v) \\
& - \big[(1-u)(1-v)P_{00} + u(1-v)P_{10} \\
& \quad + (1-u)vP_{01} + uvP_{11}\big],
\end{aligned}
\end{equation}
where $B$, $T$, $L$ and $R$ denote the bottom, top, left and right sides and $P_{ij}$ the corners.
The interior vertices are finally snapped to $H$.

\subsection{Chains, welding and symmetry}

Since the builder often refers to an open chain by a nearby point, the resolution of a point to a chain has to be unambiguous and stable.
To this end, chains are first sorted deterministically by length and center.
A point is then resolved to the chain that minimizes $\max(\min(d_{\mathrm{seg}}, d_{\mathrm{cen}}), 10^{-4})$, with ties broken by $d_{\mathrm{seg}}$, where $d_{\mathrm{seg}}$ and $d_{\mathrm{cen}}$ denote the distances to the segments and to the centroid of the chain.
As a result, the center of concentric rings resolves to the inner ring.
In addition, each chain reports a reference point that resolves to it alone.

Welding only involves vertices on open edges, by default within $0.3\bar\ell$, and a pair of vertices is considered only if it is closer than half of the shortest edge of each vertex.
Clusters grow from the closest pairs by union--find, and two clusters merge only if they share no edge or face and every pair across them lies within the threshold, which corresponds to complete linkage.
In this way, corners where three or more patches meet are closed without collapsing neighboring vertices.

When the plan declares mirror symmetry, the builder constructs only the $+x$ half and mirrors it with \tool{symmetrize} across a plane estimated from $H$.
Until the mirroring, the coverage, the uncovered regions and the worst patches are reported for the $+x$ half only, so that the builder is not drawn to the other side, whereas the gates are always evaluated on the whole mesh.
To estimate the mirror plane robustly, we mirror 600 samples of $H$ across candidate planes $x = c$, which comprise 41 positions within half a span of the bounding-box center together with $c = 0$, and measure the distances of the mirrored samples to $H$.
The candidates are compared by the median distance, which tolerates asymmetric parts that cover almost half of the samples.
Ties within $10^{-4}D$ are broken by the 80th percentile, which separates shapes elongated along $x$, and then by the distance to the box center.
Finally, golden-section search refines the selected plane.

\section{Metrics and checks in the loop}
\label{sec:supp-metrics}

The shape metrics compare $M$ with $H$ in both directions.
Specifically, we draw 3,000 area-weighted points on each surface with a fixed seed, so that an unchanged mesh yields the same numbers, and measure the distance from each point to the nearest point of the other surface relative to $D$.
Denoting the two sets of distances by $d_{M \to H}$ and $d_{H \to M}$, we compute
\begin{equation}
\begin{aligned}
\mathrm{Chamfer} &= \tfrac{1}{2}\big(\operatorname{mean} d_{M \to H} + \operatorname{mean} d_{H \to M}\big),\\
\mathrm{HD95} &= \max\big(P_{95}(d_{M \to H}),\, P_{95}(d_{H \to M})\big).
\end{aligned}
\end{equation}
Normal consistency is the mean absolute cosine between the face normal at a sample and the normal of the other surface at its nearest point, taken over the samples closer than $0.02D$.
The thresholds of \cref{tab:gates} follow hand-made retopologies measured against their dense inputs, whose Chamfer distances lie between $0.001D$ and $0.004D$.

Beyond these global numbers, the metrics also locate where the fit is worst.
To this end, $k$-means splits the samples of $H$ into 24 patches of about equal area.
Since the split depends only on $H$, the patch identifiers persist across rounds.
Every sample of both surfaces is assigned to the nearest patch center, and each patch reports its local Chamfer distance, HD95 and maximum distance, the view that its surface faces most, the pixel of its center in that view, and whether $d_{M \to H}$ or $d_{H \to M}$ dominates, which is marked as \emph{off} or \emph{missed}, respectively.
The metrics list the six worst patches by HD95 together with the median over all patches, which distinguishes a single outlier from a uniformly coarse fit.
Moreover, \tool{shape_check} repeats this measurement with 20,000 samples per surface inside a sphere and returns up to five well-separated worst spots.

Coverage is complemented by a report of the uncovered regions.
The sampled vertices of $H$ that are farther from $M$ than the coverage tolerance are binned into voxels of size $D/16$ and merged by 26-connectivity, and the five largest clusters are reported with their centers, shares and bounding boxes.
When the coverage gate fails, these clusters are passed on to the task of the next round, in the same way as a failed shape gate passes on the three worst patches.

Finally, the process gate relies on the build log.
Before and after every editing call, the orchestrator reads the face and vertex counts of $M$, except for rollbacks and mirroring, which legitimately change many faces.
The differences are appended to the build log of the round, whose last 80 entries are given to the critic.
A call that exceeds the limits of \cref{sec:building} is marked in the log and reported to the builder together with the observation of the call, and it turns into a failure of the process gate at the end of the round.

\section{Orchestration and robustness}
\label{sec:supp-orch}

In the orchestrator front end, all models are called through an OpenAI-compatible gateway, and their identifiers are listed in \cref{tab:supp-models}.

\begin{table}[h]
\caption{\textbf{Model identifiers} used in the experiments of \cref{sec:exp}.}
\label{tab:supp-models}
\centering
\footnotesize
\begin{tabular}{@{}ll@{}}
\toprule
Role & Model identifier \\
\midrule
Sketcher & \texttt{gemini-3.1-flash-image} \\
Planner & \texttt{gemini-3.1-pro-preview} \\
Builder & \texttt{claude-opus-5-5}, falling back to \texttt{gpt-5.6} \\
Critic & \texttt{gemini-3.1-pro-preview} at temperature 0 \\
\bottomrule
\end{tabular}
\end{table}

The tools are passed to the builder as function definitions with JSON schemas, which specify types, enumerations and 3D points and are validated by the API.
Every request forces a tool call and disables parallel calls.
Images returned by a tool follow as a user message, and tool arguments are sanitized to valid JSON before they enter the history.
A reply that contains only text triggers a reminder and counts as a call.
The plan images stay in the context, whereas renders older than the last two messages are replaced by placeholders.
A round ends when the builder calls \tool{finish}, with a safety cap of 500 calls.

The orchestrator is designed so that a failure of a model or of Blender never loses the current mesh.
A critic reply without an explicit \texttt{passed} field counts as a failed round.
Model failures do not count as calls.
Instead, an empty or filtered reply is retried once and then sent to the fallback model, three consecutive turns in which every model fails stop the run, and an exhausted API budget stops it at once.
Loading, planning and all rounds are wrapped in a single \texttt{try/finally} block, so that the current mesh and a result file are written whatever happens, and the exit code distinguishes accepted runs, exhausted rounds and errors.
Blender runs as a separate process that is reached over a local socket.
Each launch carries a random token, a client that disappears releases the port within two seconds, and a request that times out and whose ping also fails marks Blender as hung and stops the run.

Besides the orchestrator, which plays all roles with gateway models, a second front end lets a coding agent play the roles itself through stateless shell commands and keeps the loop state, namely the plan, the round, the task and the build log, in a session file.
In this front end, the agent plans and builds, and the critic is either a sub-agent started in a fresh context, which receives only the critic prompt, the images and the build log, or the gateway critic.
Both front ends share the prompts, the tools, the gates, the process check and the Blender operations.
The run of \cref{fig:run} and our head in \cref{fig:teaser} were built with the second front end, with Claude Opus 5.5 as planner and builder and fresh-context sub-agents of Claude Sonnet 5.5 or Opus 5.5 as critic.

\section{Experimental details}
\label{sec:supp-bench}

\subsection{Baselines}

All baselines run from their official releases.
Instant Meshes~\cite{jakob2015instant} runs in its pure-quad mode with 4-RoSy orientation and 4-PoSy position fields, and QuadWild~\cite{pietroni2021quadwild} runs on a CPU with a manifold input.
For both methods, the density parameter is searched until the face count lies within 10\% of the target, where the method allows it.
NeurCross~\cite{dong2025neurcross} optimizes its cross field per shape for 480\,s on the input decimated to 50k triangles, and the quads are extracted from the field with libQEx.
For NeurCross, inputs with genus above zero are first voxel-remeshed, and the output vertices are snapped back to the original surface.
SQuadGen~\cite{kong2026squadgen} generates a quad layout at a subdivision level of its own choice, and we keep the layout with its singularities and refine it with edge loops to the target face count.
For BPT~\cite{weng2025bpt} and DeepMesh~\cite{zhao2025deepmesh}, we use the released 8k-face model and the released 0.5B model, respectively.
These two generators and MeshAnything~V2~\cite{chen2025meshanythingv2} are conditioned on point clouds with normals sampled from the dense input, and for MeshAnything~V2 we adopt the Marching Cubes preprocessing that its authors recommend for such inputs.
Their triangles are merged into quads with the released operator of QuadLink~\cite{zhang2026quadlink} at its default settings.
Since these generators take no face count, they are evaluated at the size they emit, which is at most 1,600 faces for MeshAnything~V2.
Where a method requires a manifold input, all methods receive the same repaired mesh.
Before evaluation, all outputs pass the same cleanup, which merges duplicate vertices and removes duplicate faces, and QR is measured after the triangle-to-quad conversion.
Note that \method runs offline except for the model APIs, and that \tool{run_python} has no network access.

\subsection{Evaluation metrics}

The metrics listed in \cref{sec:setup} evaluate every result in terms of geometric fidelity, mesh validity and edge flow, and all of them are recomputed for every method with the same evaluator.
For geometric fidelity, we sample $N=40$k points $\mathcal{P}$ on the output surface $S$ and $N$ points $\mathcal{Q}$ on the input surface $S^*$, uniformly by area with a fixed seed, and compute the two-sided Chamfer distance CD and the Hausdorff distance HD as
\begin{equation}
\begin{aligned}
\mathrm{CD}&=\tfrac{1}{2D}\big(\bar d(\mathcal{P},S^*)+\bar d(\mathcal{Q},S)\big),\\
\mathrm{HD}&=\tfrac{1}{D}\max\big(d_{\max}(\mathcal{P},S^*),\,d_{\max}(\mathcal{Q},S)\big),
\end{aligned}
\label{eq:supp-cd}
\end{equation}
where $\bar d(\mathcal{X},S)$ and $d_{\max}(\mathcal{X},S)$ are the mean and the maximum distance from the points $\mathcal{X}$ to their nearest points on the surface $S$, and $D$ is the bounding-box diagonal of the input.

For mesh validity, the quad ratio QR is the share of quads among all faces, measured after the triangle-to-quad conversion.
Following~\cite{zhou2026meshpro}, we further cast parallel rays along the six axis directions and count a hit as wrong if the first face it meets is back-facing, which happens at holes, flipped faces and interpenetrating parts.
Specifically, we cast a grid of $128^2$ rays per direction over the bounding box of the mesh, together with a second set per direction tilted by a small random vector.
A mesh is regarded as broken if more than 1\% of its hits are wrong, and the broken ratio BR is the share of broken meshes.

For edge flow, Irr.\ is the share of interior manifold vertices whose valence is not four.
Since Irr.\ only inspects each vertex on its own, Loop further measures whether the strips of a mesh form loops.
Specifically, edge loops are traced straight through regular vertices and end at irregular vertices, and face loops are traced across the opposite edges of quads and end at boundaries and at non-quad faces.
A loop is regarded as simple if it passes through no vertex of an edge loop or no face of a face loop twice and its rotation index is at most 1, where the rotation index is the signed total turning of the loop projected onto its best-fit plane divided by $2\pi$.
Loop is then the smaller of two shares, namely the area share of faces on simple closed face loops, where every quad lies on two such loops, and the share of edges on simple closed edge loops, where each edge is weighted by the area of its adjacent faces.
Non-quad faces count in the denominator.
Note that we count only closed loops, since artists close loops around features such as an eye or a mouth to let them deform, which an open strip ending at a pole or a triangle cannot do.
The loop score of SQuadGen~\cite{kong2026squadgen}, in contrast, also counts open loops and thus rewards loops that are cut short by triangles, so that it gives 79--84\% to the three triangle generators but only 59\% to \method.

\subsection{Ablation}

QuadriFlow~\cite{huang2018quadriflow} in the ablation of \cref{tab:main_ablation,fig:ablation} is the remesher built into Blender 5.2.1, which we run without symmetry on the nine generated shapes.
Since its output does not match the requested face count exactly, we rescale the request until the count is within 5\% of ours.
Blender rejects five of the inputs, four because of edges below its length limit and one because of the non-manifold edges that merging coincident vertices creates.
We therefore decimate two of them to 200k triangles first, and load the other three without merging and remesh them at ten times their size before scaling them back, which leaves the surface unchanged.
The colored strips of \cref{fig:ablation} are computed in the same way as in \cref{fig:qualitative}, for 46 closed loops of our six meshes.
In this figure, the monkey is Blender's Suzanne~\cite{blender}, which is not among the nine shapes of \cref{tab:main_ablation}.
Our mesh of it has 2,018 quads, and QuadriFlow, run with the boundaries preserved, yields 1,947 quads.
The dog is the 3,450-quad mesh of \cref{fig:teaser}, for which QuadriFlow is rerun at that budget and yields 3,428 quads.

\subsection{Animation}

The rig of \cref{fig:anim,tab:anim} is defined as a set of functions of the rest position, so that the same deformation can be evaluated at the vertices of every mesh.
It is built from the dense input alone.
Specifically, the eyelid openings and the eyeball surfaces are measured on the input, and the brows, the ear roots, the mouth line and the hinge of the jaw are picked on its orthographic views.
The eyelids slide toward a closing line through the two eye corners while staying in front of the eyeball, the ears turn about their roots, the part of the muzzle below the mouth turns about the hinge, and the muzzle bends sideways about its base.
The blink closes the lids by 97\% and the half blink by 55\%.
The eyeballs, which are separate parts in all three meshes, do not move with the lids.

The two animated meshes are ours and that of QuadriFlow for the monkey in \cref{fig:ablation}, and both are displayed as their Catmull--Clark surfaces after two subdivision steps.
Note that the mesh of QuadriFlow closes the four openings of the input and keeps only 6 of its 336 boundary edges, so that quads cover its eyelid openings.
In \cref{tab:anim}, a quad counts as deforming when the pose changes the ratio of its two principal stretches by more than 5\%, which applies to 71 to 498 quads per mesh and pose.
Shear is the mean absolute change of the four corner angles of a quad, averaged over the deforming quads with area weights.
The deformation of a quad is taken as the linear map between its two mean edge vectors at rest and in the pose, and Align is the smallest angle between the principal directions of this map and the two edge directions, averaged with weights of area times strain.
Align is thus 0 when the edges follow the deformation and about $22.5^\circ$ when they are unrelated to it.

\subsection{Figures}

A strip is the chain of quads reached by repeatedly crossing to the opposite edge of a quad, and all colored strips in our figures are traced in this way.
In \cref{fig:teaser}, the green head is our mesh of a generated human bust, which has 7,099 quads and 117 strips that are all closed, and nine of its loops are colored, namely three around each eye and three around the mouth.
The red head is the result of QuadriFlow in Blender 5.2.1 without symmetry on the same input decimated to 200k triangles, which has 6,902 quads and 35 strips, 17 of which are closed.
For each colored loop, the strip colored on the red head passes through the quad nearest to the lowest quad of the loop, in the direction closest to that of the loop, and is followed for the length of the loop in both directions.
None of these nine strips closes within that length.
The five blue meshes come from an earlier version of our system without the process rules and the shape gates, at budgets of 2,000 to 3,500 faces, namely a full-body character with 2,825 quads, the rabbit with 2,744 quads, Blender's Suzanne~\cite{blender} with 2,018 quads, a smiling bust with 3,308 quads and a dog head with 3,450 quads.
Note that the input of Suzanne has separate eyeballs and four open boundaries.

The colored strips of \cref{fig:qualitative} are computed in the same way for the 61 closed loops of our eight meshes, with the baselines set up as described above.
The last row of \cref{fig:qualitative,fig:qualitative-gen} shows an extra set run with the same settings, namely Suzanne with a target of 3,000 faces, for which our mesh has 2,018 quads, and a generated full-body character with a target of 8,000 faces, for which our mesh from the earlier version has 14,456 quads.
On Suzanne, NeurCross runs on a copy of the input whose eye openings are closed, and SQuadGen runs on a voxel-remeshed copy.
In these two figures, the smiling bust, the stylized head and the dog are also meshes of the earlier version, and the dog is the 3,450-quad mesh of \cref{fig:teaser}, whereas the baselines were run for a target of 5,992 faces.
Finally, the meshes of \cref{fig:teaser} and our meshes in \cref{fig:qualitative,fig:qualitative-gen,fig:ablation} are displayed as their Catmull--Clark surfaces after two subdivision steps, with lines drawn along the edges of the original mesh, while the meshes of the other methods in the latter figures are displayed as they are.

\end{document}